\ifdefined\pdfminorversion\pdfminorversion=7\relax\fi
\documentclass[pdflatex,sn-mathphys-num]{sn-jnl}
\usepackage{graphicx,booktabs,amsmath,amssymb,bm,microtype,xcolor}
\usepackage{url}
\hypersetup{hidelinks,bookmarksdepth=2,pdfauthor={Yusheng Chen, Ziyu Xu, Yi-Xin Liu, Jianfeng Li},
  pdftitle={Digital Tycho: Benchmarking scientific discovery by AI through active telescope observations}}
\usepackage{bookmark}
\usepackage{placeins}
\newcommand{\AU}{\,\mathrm{AU}}
\newcommand{\pvec}{\boldsymbol P}
\newcommand{\unitv}[1]{\widehat{\boldsymbol{#1}}}
\newcommand{\dd}{\boldsymbol d}

\begin{document}

\title[Digital Tycho]{Digital Tycho: Benchmarking scientific discovery by AI through active telescope observations}

\author[1]{\fnm{Yusheng} \sur{Chen}}
\author[1]{\fnm{Ziyu} \sur{Xu}}
\author*[1]{\fnm{Yi-Xin} \sur{Liu}}\email{lyx@fudan.edu.cn}
\author*[1]{\fnm{Jianfeng} \sur{Li}}\email{lijf@fudan.edu.cn}

\affil[1]{\orgdiv{State Key Laboratory of Molecular Engineering of Polymers, Research Center of AI for Polymer Science, and Department of Macromolecular Science}, \orgname{Fudan University}, \orgaddress{\city{Shanghai}, \country{China}}}

\abstract{Many AI approaches to force-law discovery begin with prepared trajectory data, leaving the preceding observations outside the task. Digital Tycho tests whether AI can gather evidence for force-law inference through active telescope observations. From a rotating planet, an investigator controls a virtual telescope in a Solar System-like planetary system whose force law may differ from Newtonian gravity. Each exposure returns an image, not a trajectory. Measurements can combine image and context: for a centered target, the image confirms identity while pointing supplies direction. The task is to infer the planet's axial tilt, relative masses, and the law of attraction. Across 19 agent setups using different LLMs and effort settings on randomized assignments, only three earned credit for identifying the form of the force law. A separate study on fixed systems illustrates three lessons about scientific discovery. A good fit need not identify a law: different conditions can test it, and a longer baseline can reveal weak differences at fixed parameters. An unknown absolute mass scale, by contrast, can leave different force normalizations indistinguishable for every observation. These cases motivate seeking observable combinations that cancel shared unknowns or remain invariant under a degeneracy, as well as independent constraints. The benchmark lets us ask which measurements an agent seeks when several laws fit and what the resulting evidence can establish.}

\keywords{Scientific discovery, Artificial intelligence, Active observation, Celestial mechanics, Model discrimination}

\begingroup\colorlet{blue}{black}\maketitle\endgroup
\raggedbottom
\newpage

\section{Introduction}
\label{sec:intro}
When force-law inference starts from prepared trajectories, the observations needed to establish them lie outside the task. From Earth, Mars sometimes appears to reverse direction against the stars. An observer sees neither orbit and does not feel Earth moving; explaining the motion requires measurements and reasoning about the observer's motion. Recognizing a spherical Earth was one problem \cite{aristotle}; placing Earth among the planets was another \cite{cop}.

Tycho Brahe measured directions; Kepler used observations of Mars to infer its orbit while accounting for the motion of the observing planet \cite{tycho,kepler}. Galileo's repeated observations of lights near Jupiter showed that bodies could circle a center other than Earth \cite{gal}. Building on this accumulated observational evidence, Newton's conceptual insight united terrestrial weight and the Moon's motion under universal gravitation \cite{newton}. This progression illustrates the importance of both evidence and insight in scientific discovery. Our title recalls this history, while our work constructs a setting in which agents can build observational evidence for force-law inference.

AI studies of scientific discovery begin from different kinds of evidence: AI Feynman uses numerical examples \cite{ai}, and Lemos \emph{et al.} recover orbital interactions from trajectories \cite{lemos}. SciNet learns a heliocentric representation from geocentric angles \cite{scinet}, symbolic regression infers dynamics from distorted video \cite{video}, and AI-Newton constructs concepts across mechanics experiments \cite{ainewton}. When trajectories are supplied, the observations and choices that established them lie outside the inference task. Digital Tycho instead tests whether an AI investigator can collect evidence for force-law inference through active telescope observations.

How can we tell discovery from recall? One approach restricts what a model has read. An experiment discussed in \emph{Nature} trained a language model on texts selected to predate 1900 and asked whether it could reconstruct ideas from relativity and quantum mechanics \cite{ball,hla}. We take the complementary approach: \emph{keep the investigator's knowledge and change the world}. Agents may use any existing mathematics or physics. We vary masses, axial tilt and the law of attraction so that Newtonian gravity remains a useful approximation but is no longer the answer.

\begin{figure}[!htbp]
 \centering\includegraphics[width=\linewidth]{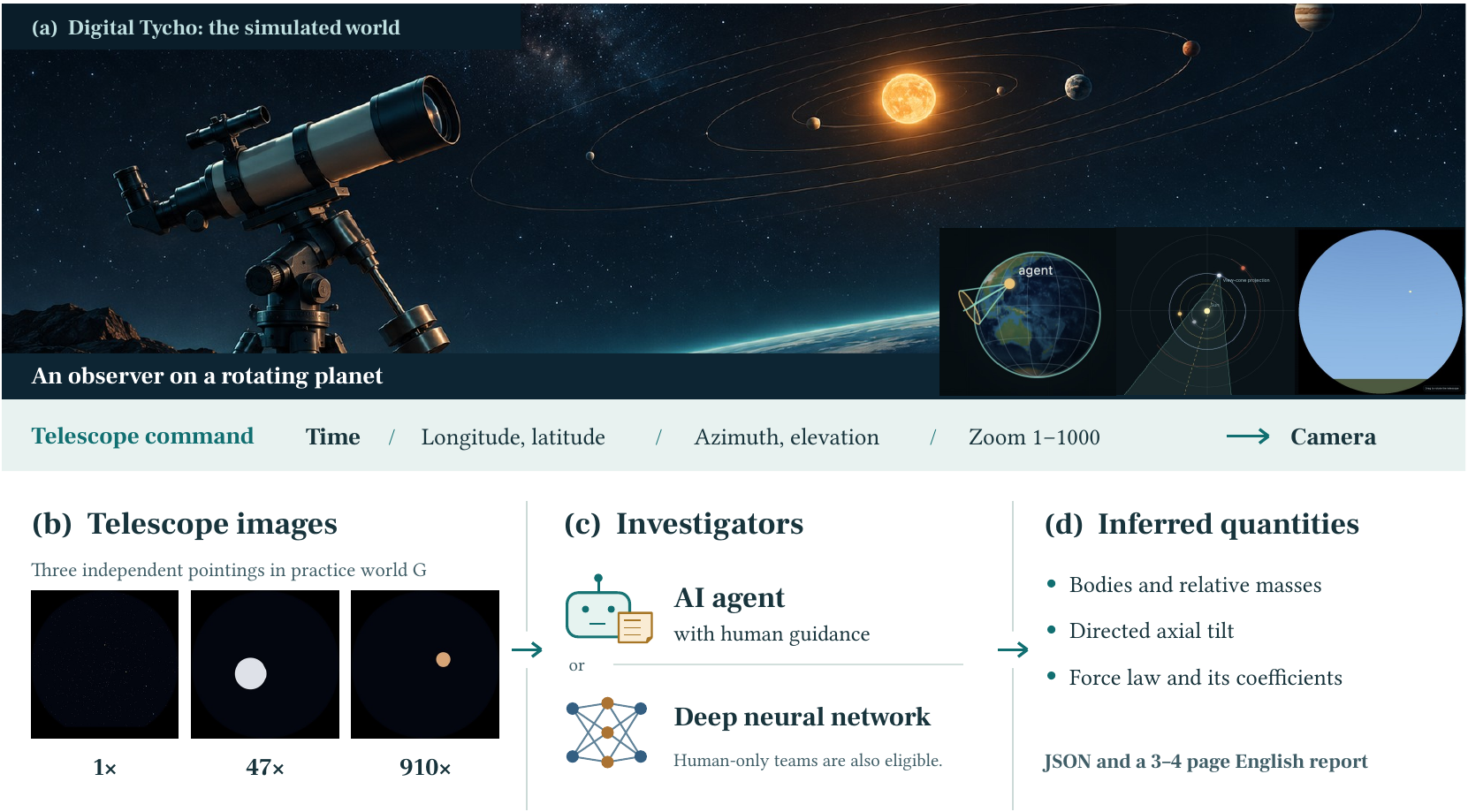}
 \caption{Digital Tycho. (a) The insets show the observing site, the telescope's field of view projected onto the orbital plane and the view through the telescope. The first two are visual aids, not camera outputs. (b) Three simulated exposures at different pointings and magnifications in a public calibration world (G in the pilot). These are not crops of a single field. (c) A human-guided agent or a learned model can select the next command. (d) The submission specifies the inferred bodies, masses, spin tilt and force law, omitting quantities supplied for that world.}
 \label{fig:overview}
\end{figure}

Interactive benchmarks already let agents design experiments \cite{discovery}. NewtonBench changes familiar laws in simulated systems \cite{newtonbench}; DiscoverPhysics lets agents run experiments in altered worlds and returns numerical trajectories \cite{discoverphysics}. In Digital Tycho the investigator lives inside the system. It can move the telescope and choose the exposure time, but cannot set a planet's orbit or read its position. Each command returns an image.

Our primary contribution is a benchmark in which an investigator controls the acquisition of evidence but not the physical system. Two agents may choose entirely different experiments in the same sky. Two classical questions become operational: which experiment discriminates between models \cite{boxhill}, and can distinct parameters give identical observations even with perfect measurements \cite{bellman}? Here the experimental record pairs each image with the command that produced it \cite{handbook}. An agent must turn these pairs into measurements and decide what to measure next when distinct laws fit the data.

We first describe the instrument (Sec.~\ref{sec:instrument}). We then use ten fixed systems to ask when changing the target, waiting longer, or obtaining an independent calibration can distinguish competing explanations (Sec.~\ref{sec:fixed}). Finally, we introduce the randomized protocol and report results for 19 agent configurations, or agent setups using different LLMs and effort settings (Secs.~\ref{sec:public} and \ref{sec:results}). The pilot lets us reconstruct a particular observing decision. The randomized assignments test final answers on new systems without intermediate grades.

\section{The telescope and the worlds}
\label{sec:instrument}

\subsection{When a telescope setting becomes a measurement}
For exposure $t$, the investigator chooses a context $c_t$ and receives an RGB image $x_t$. The command and the history available after $n$ exposures are
\begin{equation}
 c_t=(\tau_t,\lambda_t,\phi_t,a_t,h_t,m_t),\qquad
 \mathcal H_n=((c_t,x_t))_{t=1}^{n}.
 \label{eq:history}
\end{equation}
Here $t$ indexes queries, not orbital time. In a specified world, $\tau_t$ is elapsed time in days, $\lambda_t,\phi_t$ are east longitude and geocentric latitude, $a_t$ is azimuth from north towards east, $h_t$ is elevation and $m_t$ is magnification. All teams use the same camera calibration (Fig.~\ref{fig:overview}; see Supplementary Information, Sec.~S1). One may request another site at precisely the same $\tau_t$ or specify a fraction of a day. No coordinates of the target, object labels or initial velocities accompany the image.

The circular aperture on a $512\times512$ detector subtends $2\arctan(1/m_t)$ for $1\le m_t\le1000$. A target outside the field or below the horizon is unobserved. In the calibrated right, screen-up and forward basis $(\boldsymbol R_t,\boldsymbol T_t,\boldsymbol V_t)$, a pixel $(u,v)$ defines a ray
\begin{equation}
 \unitv n_t \ \propto\ \boldsymbol V_t+
 \frac{(u-255.5)\boldsymbol R_t+(255.5-v)\boldsymbol T_t}{255.5\,m_t}.
 \label{eq:ray}
\end{equation}
Here $u$ and $v$ are zero-based pixel coordinates increasing rightward and downward, respectively; $(255.5,255.5)$ is the image center, and $\unitv n_t$ is the unit ray direction. Suppose we steer until the image confirms that a particular disk is centered. Both pixel offsets then vanish: the measured direction is the calibrated pointing $\boldsymbol V(c_t)$. The image tells us \emph{which} pointing to accept. The pointing by itself would contain no evidence of a body there. When the disk is off axis, the image also contributes a numerical offset. Either way, the next command can depend on the paired record $\mathcal H_n$.

The telescope uses the positions of the observer and target at the same simulation time $\tau_t$, without accounting for the time light takes to reach the observer. The image model also neglects atmospheric refraction, extinction and seeing. We plan to incorporate these effects in a future version of the benchmark.

\subsection{A controlled departure from Newtonian gravity}
The simulator contains a star, eight planetary analogues and a moon of the observer's planet. The partially specified and practice systems also contain a satellite of a giant planet. Investigators know the camera and a vocabulary of possible bodies. Among scored systems, only designated ones disclose the inventory and either masses or a law (Sec.~\ref{sec:public}). For the generating laws, take positions $\boldsymbol r_i$ relative to the instantaneous star in nonrotating ecliptic axes, in units of one astronomical unit (AU), and define
\begin{equation}
 \begin{gathered}
 \dd=\boldsymbol r_j-\boldsymbol r_i,\quad r=\|\dd\|,\quad
 \pvec=\tfrac12(\boldsymbol r_i+\boldsymbol r_j),\\
 \boldsymbol F_{i\leftarrow j}=b_i b_j\,\frac{\dd}{r^3}\,K(r,\pvec).
 \end{gathered}
 \label{eq:force}
\end{equation}
In Eq.~\eqref{eq:force}, $i$ and $j$ label bodies, $\dd$ is the separation vector from $i$ to $j$, $r$ is its length, and $\pvec$ is their midpoint relative to the star. $\boldsymbol F_{i\leftarrow j}$ is the force on $i$ due to $j$. $M_i$ and $M_{\rm obs}$ are the masses of body $i$ and the observing planet, respectively. Here $b_i=M_i/M_{\rm obs}$ and the force unit is $G_0 M_{\rm obs}^2/{\rm AU}^2$, where $G_0$ is the reference gravitational constant. In AU and days, the contribution of $j$ to the inertial acceleration of $i$ is $\mu_{\rm obs} b_j\dd K/r^3$, with $\mu_{\rm obs}=G_0 M_{\rm obs}$ expressed in $\mathrm{AU}^3\,\mathrm{d}^{-2}$. The force uses star-relative positions; to evolve those coordinates one must subtract the star's acceleration. The factor $K$ is dimensionless and symmetric under exchange of the two bodies. On exchanging $i$ and $j$, $r$ and $\pvec$ are unchanged, while $\dd$ reverses direction. Each pair exerts equal and opposite forces along $\dd$, but their dependence on the midpoint need not admit a potential of separation alone. Newtonian gravity has $K=1$; the randomized systems satisfy $|K-1|<0.022$. The agent may use that inverse-square approximation to plan observations, estimate masses and search for discrepancies.

Two thought experiments distinguish the roles of $K$. First, translate a planet and its moon together relative to the star, keeping their separation fixed. A factor $K(\pvec)$ acts as a position-dependent coupling $G_{\rm eff}(\pvec)=G_0K(\pvec)$ in their mutual force. Dependence on $R=\|\pvec\|$ alone preserves spherical symmetry about the star, whereas dependence on individual components of $\pvec$ can select a preferred direction. Now vary $r$ at fixed midpoint. If $K$ changes, the force no longer follows the inverse-square law at that location. Both effects can coexist. For a star--planet pair, however, $R=r/2$, so one cannot vary these distances independently.

We perturb the attraction without introducing a repulsive core. In the Lennard--Jones model of a molecular pair, repulsion balances attraction at the equilibrium separation. By contrast, a circular orbit requires a nonzero inward force to provide the centripetal acceleration. Here $K>0$ throughout the simulated range.

\begin{figure}[!htbp]
 \centering\includegraphics[width=\linewidth]{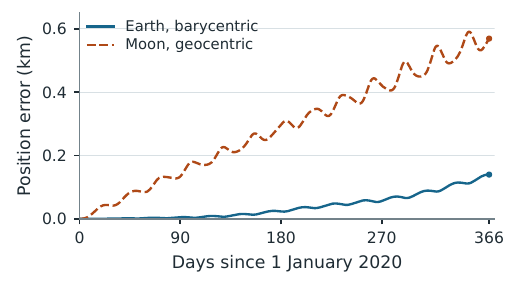}
 \caption{One year of Solar System propagation with IAS15. Curves show the three-dimensional position differences from JPL DE440s for the Earth relative to the Solar System barycenter and the Moon relative to the Earth. The endpoint differences at 366 days are 0.140 and 0.569~km, respectively.}
 \label{fig:accuracy}
\end{figure}

\subsection{A one-year test of the orbital integrator}
We took positions and velocities on 1 January 2020 from the JPL DE440s ephemeris \cite{park}. We then used IAS15 (Integrator with Adaptive Step-size control, 15th order) \cite{ias} to propagate the Sun, eight planets, Moon and Pluto system for a year without fitting later positions. The same integrator is used to propagate the benchmark worlds, motivating this one-year comparison with a Solar System reference.  For this calibration we included first post-Newtonian corrections and Earth's nonspherical gravity \cite{rebx}.

Over 366 daily comparisons, the root-mean-square position differences were 55~m for the Earth and 333~m for the Moon (Fig.~\ref{fig:accuracy}; Supplementary Information, Sec.~S1). These residuals test the force model and integrator together over one year. They do not bound the error over a millennium in worlds using Eq.~(\ref{eq:force}).

\FloatBarrier
\section{What can an observer infer from inside the system?}
\label{sec:fixed}
We use a fixed pilot to follow the reasoning behind individual exposures. A human-guided Codex agent made five submissions on ten systems, denoted A--F and H--K. The letters in this section refer to these fixed skies. The researcher set the goal and authorized revisions. The agent wrote the image-analysis and integration code, chose exposures and tested candidate laws. It issued 7,551 distinct commands on scored worlds initially and obtained a further 12,063 images. Rounded aggregate scores guided revisions. We compared the entries with the generating parameters only afterwards (Supplementary Information, Sec.~S2). We distinguish forecasts recorded before new exposures from consistency tests on fitted data. We also report retrospective calculations to ask what the instrument could have revealed, without crediting these findings to the agent.

The fixed systems discussed here are separate from the systems used in the randomized benchmark in Section 4. This separation lets us disclose force-law details for the fixed systems without revealing those of the benchmark systems.

\subsection{What does the image measure?}
To measure axial tilt and distance, the agent tracked the central star against the stellar background and compared simultaneous sightlines from different sites.

The agent registered overlapping fields against distant stars, accounting for changes of site, pointing and time. A fixed star should then return to the same direction. A residual might indicate motion or simply a mismatch. The agent tested whether the displacement predicted where to find the source on another date. It used appearance templates from practice, widened the field after a miss and revisited candidates at higher magnification.

The stellar background defined a common frame. In that frame the agent fitted a plane to the central star's apparent track and used time-ordered cross products to orient its normal. This normal approximates fixed ecliptic north $\unitv k$. The tilt is $\arccos(\unitv s\cdot\unitv k)$ for directed spin pole $\unitv s$, not the acute angle between planes. Longitude requires a separate convention (Supplementary Information, Sec.~S2). Across ten systems the largest absolute tilt error was $0.00274^\circ$; the estimates never changed.

Suppose two sites center the same object simultaneously. Let $c_1$ and $c_2$ be their exposure contexts, and $\boldsymbol V(c_i)$ the calibrated unit pointing at site $i$ in a common frame. For a small parallax $p$ in radians, let $B_\perp(c_1,c_2)$ be the length of the site-to-site baseline projected perpendicular to the line of sight. The estimated range $D$ is
\[
 p=\arccos\!\big[\boldsymbol V(c_1)\cdot\boldsymbol V(c_2)\big],
 \qquad D\simeq\frac{B_\perp(c_1,c_2)}{p}.
\]
The images confirm identity and alignment; the contexts together yield the range estimate $D$. In practice the agent also used measured disk offsets in Eq.~(\ref{eq:ray}) and checked two stations' prediction at a third (Supplementary Information, Sec.~S2). In sky H, on day 3.35, the apparent orbit put a companion about $0.0106$~AU either in front of or behind its host. Parallax across 11,691~km of projected baseline placed it behind.

\begin{figure}[!htbp]
\centering
\includegraphics[width=\linewidth]{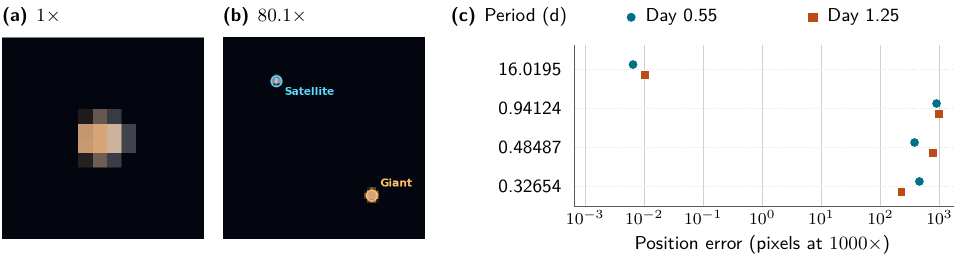}
\caption{Separating a companion from its host and testing four orbital periods in sky K. (a) A blended source. (b) A second exposure in the same direction at the same epoch. Labels show the agent's identifications. (c) Errors in the predicted position of the companion relative to its host. Angular errors are expressed as equivalent offsets at $1000\times$ on a logarithmic scale; they can exceed the detector width.}
\label{fig:alias}
\end{figure}

\subsection{Which change of viewpoint or cadence breaks an ambiguity?}
Several orbital periods can fit the same daily observations. The agent tested them by returning at times when their predictions diverged.

In K the law was given. The period was not. Increasing magnification separated the two bodies (Figs.~\ref{fig:alias}(a) and \ref{fig:alias}(b)). It could not settle the period. For a frequency $f$ in cycles per day, the phases $2\pi f\tau$ and $2\pi(f+1)\tau$ coincide modulo $2\pi$ at integer days $\tau$. The agent recorded predictions for four candidate periods and then requested images at days 0.55 and 1.25. The 16.0195-day orbit missed by only 0.0065 and 0.0103 equivalent pixels. All three shorter periods missed by more than 200 pixels on both dates (Fig.~\ref{fig:alias}(c)). A retrospective check kept seven integer-day measurements and added two visits of three exposures each. Four solutions survived on an integer-day grid and two at a half-day offset. A quarter-day offset left just one, as did the evenly spaced sequence starting at day 0 with visits at 0.625 and 1.25 days. What mattered was breaking the sampling symmetry, not irregularity itself (Supplementary Information, Sec.~S2).

\subsection{One gravitational scale for two moons}\label{sec:two-moons}
If two laws fit one moon equally well, what can a second moon tell us? In sky J the mass ratios were known, so the agent could ask whether each law gave the same gravitational scale $\mu_{\rm obs}=G_0M_{\rm obs}$ for both orbits.

\begin{figure}[!htbp]
\centering
\includegraphics[width=\linewidth]{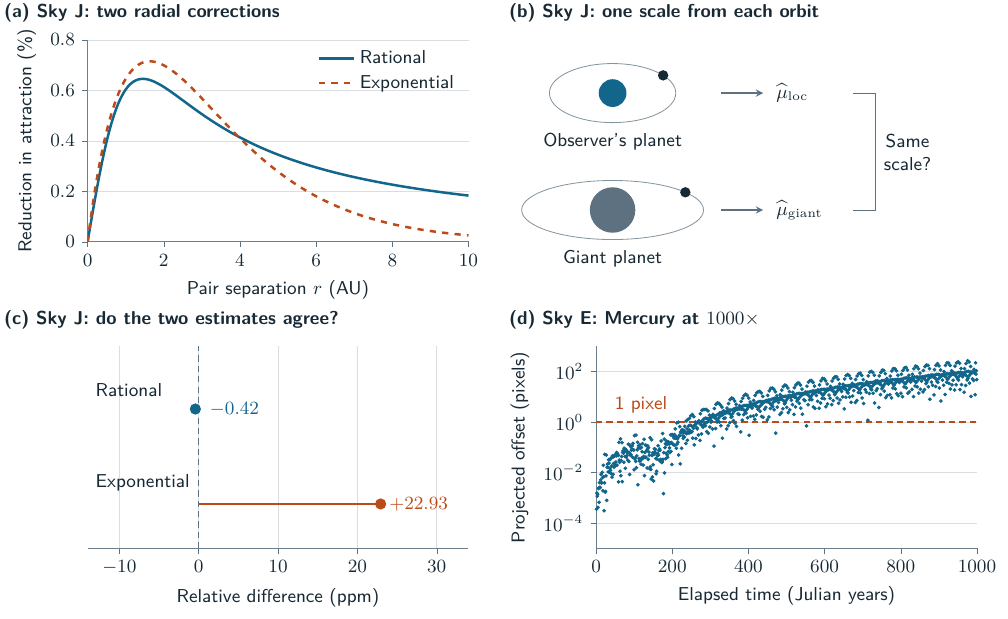}
\caption{Testing a law with a second moon or a longer record. (a) Fitted reductions in attraction relative to Newtonian gravity in sky J. (b) Two orbits yield estimates of the same gravitational scale (schematic). (c) Fractional difference between the giant and local estimates, relative to the latter, in parts per million (ppm). (d) Projected offset between the two predictions for Mercury in Sec.~\ref{sec:weak}. Each point represents a visit at a multiple of 365 days. The dashed line marks one pixel at $1000\times$.}
\label{fig:tests}
\end{figure}

Both candidates weaken gravity most at an intermediate separation $L_i$. At large distances the correction falls off as $1/r$ for the rational law and exponentially for the other (Fig.~\ref{fig:tests}(a)):
\begin{equation}
 K_{\rm rat}=1+c_{\rm r}\frac{u_{\rm r}}{1+u_{\rm r}^2},
 \qquad K_{\rm exp}=1+c_{\rm e}u_{\rm e}e^{-u_{\rm e}},
 \qquad u_i=r/L_i .
 \label{eq:radial}
\end{equation}
The agent fitted each amplitude $c_i<0$ and length $L_i$ to observations through day 132, then held them fixed. Over one moon's narrow range of separations, an error in the force law can mimic a change in mass (see also Sec.~\ref{sec:newtonian-baseline}). At the other moon's orbital radius the required change may be different. The agent therefore fitted the orbits separately and divided each binary gravitational parameter by the sum of the two relative masses to estimate $\mu_{\rm obs}$ (Fig.~\ref{fig:tests}(b)).

For the giant planet's moon, both fits left an rms residual of 0.016 equivalent pixels at $1000\times$. Yet the two moons' estimates differed by just 0.42 parts per million for the rational law, compared with 22.93 for the exponential law (Fig.~\ref{fig:tests}(c)). This consistency check favored the correct form of the force law, but reused some calibration data (Supplementary Information, Sec.~S2.1).

\subsection{Waiting for a weak signal: height above the ecliptic}
\label{sec:weak}
Can a correction missed over a short arc become visible with time? In sky E we compared linear and saturating height corrections over a millennium, holding the masses, initial states and force coefficients fixed.

The submitted correction was linear in the ecliptic height $Z=\pvec\cdot\unitv k$ of the pair's midpoint. With $a=-1.5\times10^{-4}$ and $L\simeq1.406\AU$, the generating law was
\begin{equation}
 K-1=\frac{a\tanh z}{1+(r/L)^2},\qquad z=Z/L .
 \label{eq:height}
\end{equation}
Near the ecliptic, $\tanh z=z-z^3/3+O(z^5)$, so the first departure from linearity is cubic. Inclining a satellite's orbit need not move the midpoint of the pair far from the ecliptic.

To isolate the effect of saturation, we replaced $\tanh z$ by $z$ in Eq.~\eqref{eq:height}. The predictions for Mercury differed by only $3.1\times10^{-6}$ equivalent pixels at $1000\times$ after 30 days. At day $105\,850$, a selected epoch about 290 years after initialization, the difference was 3.19 pixels. We then checked every 365 days [Fig.~\ref{fig:tests}(d)]. At 283 of the 300 epochs from the 301st through the 600th, both the projected centers and the centers measured in the images differed by at least one pixel (Supplementary Information, Sec.~S5). Small differences in acceleration can accumulate into a measurable phase shift. This is a fixed-parameter comparison, not a demonstration of identification after refitting.

\subsection{When no exposure fixes the force scale}\label{sec:scale-freedom}
Could an unlimited record of orbits fix the absolute force scale? In skies A and C we looked for a single rescaling of all masses that would exactly offset a change in the law at every position and separation.

Take $w=r/L$ in A or $w=(R/L)^2$ in C. The two possible dependences $w/(1+w)$ and $1/(1+w)$ look quite different: one rises and one falls. Yet their sum is one. When the absolute gravitational parameter $\mu_{\rm obs}$ is unknown, changing the amplitude and the overall scale can make the accelerations identical for every pair in every configuration (Supplementary Information, Sec.~S6). These are alternative descriptions of the dynamics, not the same force in the examiner's fixed units. Resolving the normalization requires information independent of the orbits, or a convention specifying the scale. The two-moon comparison in Sec.~\ref{sec:two-moons} instead tests the consistency of fitted scales across different orbital radii.

\subsection{From measurements to a submitted law}
To follow the path from measurements to a submitted law, we tracked five successive submissions to the same ten fixed historical skies, A--F and H--K. Each submission provided the requested force-law and inventory answers; its overall score combined the two groups, each worth 50 points (Supplementary Information, Sec.~S2). The service returned a rounded total, not a list of individual errors. The agent used this feedback together with images and practice-world evidence to revise its candidate answers, including force-law expressions and masses, before submitting again. The five entries are therefore dependent revisions, not independent trials.

Each total summarizes tests of the force-law family and numerical force, as well as body counts, masses and tilt. The five scores were 79, 78, 84, 93 and 97. Revising radial and directional terms alone did not help. Later entries used a shared scale for two distances and tested saturating responses along signed axes. From the first to the last entry, the displayed family contribution rose from 8 to 25 points, whereas numerical force rose from 27 to 28. The last revision also updated masses. Seven of eight withheld force families matched after algebraic reparameterization.

An improved grade need not imply better forecasts. Compared with entry 4, the alternatives reduced median lunar position errors in F (605 to 18~km) but increased them in D (53 to 120~km). These conditional forecasts used other optical tracks and were checked against lunar images on nine later dates per sky. They earned no points.

The history shows how a solution evolved under feedback. It cannot assign the gain to an observing policy: the images, fitted models and information from the scores all changed.

\section{The randomized benchmark}
\label{sec:public}
\subsection{New systems without intermediate feedback}
In the fixed study an investigator could learn from the score as well as from the sky. Without intermediate score feedback, the benchmark provides two fully disclosed practice worlds and reserves 150 systems for evaluation. Each spans 1,000 Julian years. The systems start from Solar System analogues at independently sampled epochs and differ in masses, velocities, spin and force law.

Each team draws ten systems three times, without replacement within the team. Each draw has six blind systems (no inventory, masses or law) and four partial systems. Two supply the inventory and masses, so the agent can concentrate on the force. Two supply the inventory and full law, so the agent can infer masses from their dynamical effects. Every system requires the directed tilt. The three groups come from separate pools of 50; they do not present matched views of one sky.

Photography is unlimited subject to rate limits. Reconnecting restores the same draw. Teams submit mathematical expressions in a restricted format, the missing inventory and tilt fields, and a three- or four-page English report. The report documents sources and checks but earns no points. Acceptance seals the draw. Scores are released together after all three draws.

A team can therefore revise a hypothesis using a new exposure, but not using a score on the same system. Repeated draws reduce dependence on one assignment without equalizing difficulty. Two independently assigned teams share $18^2/50+2(6^2/50)=7.92$ of 30 systems in expectation. Randomization limits but cannot prevent information sharing.

\subsection{A good fit alone does not establish the form of the force law}
For draw $d$, let $B_d$ and $P_d$ be the mean world scores (each out of 100) in the blind and partial groups. The grade is
\begin{equation}
 \mathcal S=\frac{1}{3}\sum_{d=1}^3\left(\tfrac12 B_d+\tfrac12 P_d\right).
 \label{eq:score}
\end{equation}
In a blind system, the scores for the form of the force law, numerical force, and inventory including tilt have equal weight. The rubric calls the form score the family score. With masses given, family, numerical force and tilt carry 45, 45 and 10 points. With the law given, stellar-normalized mass ratios and tilt carry 80 and 20. Forecasts and trajectories earn no points (Supplementary Information, Sec.~S3).

The examiner tests pairs that the telescope may never see. With the submitted constants fixed, the numerical test checks the force vector and its dependence on separation at fixed midpoint. The family test accepts a structural match or a two-way numerical fit as coefficients vary. An extra term can vanish in one direction but prevent a match in reverse. Poor conditioning can also cause failure. The test compares forces in the specified units. It does not fit an additional absolute mass scale. Thus a failure need not imply different optical predictions (Supplementary Information, Sec.~S6), and a numerical pass does not prove functional identity. Grading uses no language model.

\section{Results on randomly assigned systems}
\label{sec:results}
The archive covers 19 configurations with three draws each (57 submissions). Each label includes a model and an effort setting. Agent software, instructions, computing budgets and observing policies can also differ. The comparison is between complete runs.

\begin{figure}[!htbp]
 \centering\includegraphics[width=\linewidth]{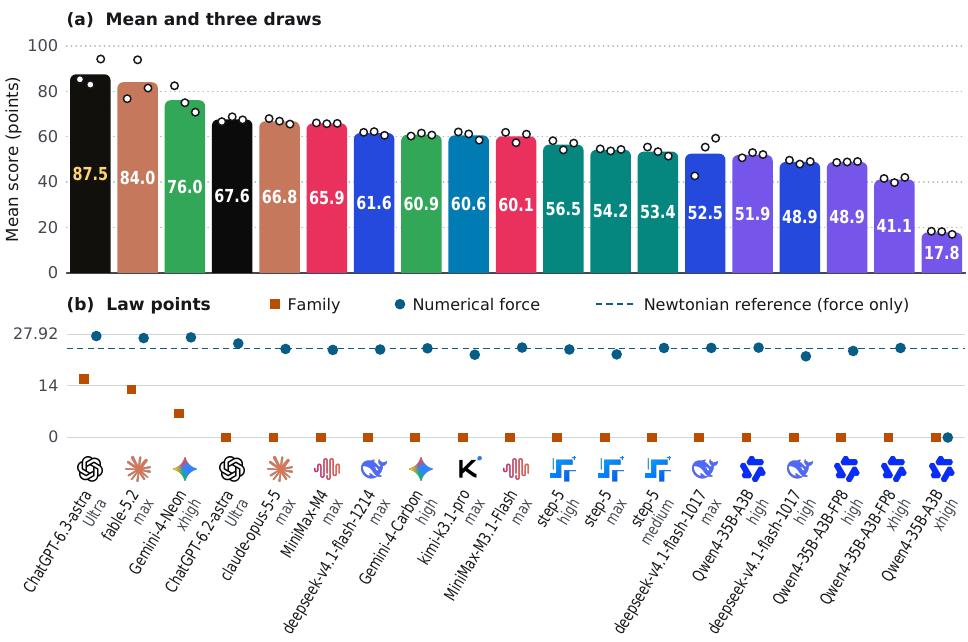}
 \caption{Scores on randomly assigned systems. (a) Bars show means out of 100. Circles show each configuration's three draws, unmatched across configurations. (b) Family and numerical force points in the same order, each out of 27.92. The dashed line is the pool-average Newtonian reference for numerical force alone. The fixed systems are excluded.}
 \label{fig:comparison}
\end{figure}

\subsection{Why a strong Newtonian baseline is useful}\label{sec:newtonian-baseline}
How far can a familiar law take an agent? Without images, $K=1$ earned an expected 24.15 of 27.92 numerical force points (86.5\%) over the 100 systems requiring a law. Of the 16 configurations without family credit, 15 scored 22.02--25.49 on this component (Fig.~\ref{fig:comparison}). The control is a pool average, not a total grade or a matched comparison with the agents' draws (Supplementary Information, Sec.~S3).

The corrections are small. Half the numerical score tests a slope at fixed midpoint, direction and masses. For positive $K$ in Eq.~(\ref{eq:force}),
\begin{equation}
 s=-2+\frac{\ln K(1.8r,\pvec)-\ln K(r,\pvec)}{\ln 1.8}.
 \label{eq:slope}
\end{equation}
A factor depending only on $\pvec$ cancels from this slope, giving $s=-2$. The radial corrections in Eq.~\eqref{eq:radial} generally change it. The examiner can vary $r$ at fixed $\pvec$, whereas a star--planet pair always has $R=r/2$. The vector test remains sensitive to both types of correction.

At one geometry, the acceleration due to $j$ constrains the product $\mu_{\rm obs} b_jK$, not its factors separately [Eq.~(\ref{eq:force})]. When masses and the law are unknown, refitting masses and initial states can mask a change in the law, as in planetary ephemeris tests \cite{ephemerides}. Ruling out a candidate can require extremely precise astrometry: the signal to resolve is the difference between the predicted directions \emph{after} refitting. Sec.~\ref{sec:two-moons} tests fitted scales across two orbits, whereas Sec.~\ref{sec:scale-freedom} describes an exact normalization freedom.

\begin{table}[!htbp]
\centering
\caption{Mean scores and individual draws for 19 configurations. Force denotes numerical agreement, not coefficient error. The last four columns give three-draw means. Each block contributes up to 50 points. Law points are included in the totals. Scores are independently rounded.}
\label{tab:comparison}
\fontsize{8.25}{10.6}\selectfont
\setlength{\tabcolsep}{1.8pt}
\renewcommand{\arraystretch}{1.07}
\begin{tabular*}{\linewidth}{@{\extracolsep{\fill}}lcrrrrrrrr@{}}
\toprule
 & & \multicolumn{4}{c}{Total score} & \multicolumn{2}{c}{Block means} & \multicolumn{2}{c}{Law points} \\
\cmidrule(lr){3-6}\cmidrule(lr){7-8}\cmidrule(l){9-10}
Model & Effort & Draw 1 & Draw 2 & Draw 3 & Mean & Blind & Partial & Family & Force \\
\midrule
ChatGPT-6.3-astra & Ultra & 85.26 & 82.92 & 94.19 & \textbf{87.45} & 41.42 & 46.03 & 15.83 & 27.51 \\
fable-5.2 & max & 76.71 & 93.84 & 81.41 & \textbf{83.99} & 41.94 & 42.04 & 13.01 & 26.96 \\
Gemini-4-Neon & xhigh & 82.42 & 74.94 & 70.77 & \textbf{76.04} & 37.71 & 38.33 & 6.48 & 27.15 \\
ChatGPT-6.2-astra & Ultra & 66.61 & 68.75 & 67.39 & \textbf{67.58} & 30.47 & 37.12 & 0.00 & 25.49 \\
claude-opus-5-5 & max & 67.98 & 66.83 & 65.54 & \textbf{66.79} & 29.53 & 37.25 & 0.00 & 24.01 \\
MiniMax-M4 & max & 66.05 & 65.70 & 65.84 & \textbf{65.86} & 29.14 & 36.72 & 0.00 & 23.75 \\
deepseek-v4.1-flash-1214 & max & 61.91 & 62.22 & 60.58 & \textbf{61.57} & 27.78 & 33.79 & 0.00 & 23.86 \\
Gemini-4-Carbon & high & 60.27 & 61.57 & 60.71 & \textbf{60.85} & 28.18 & 32.68 & 0.00 & 24.19 \\
kimi-k3.1-pro & max & 62.06 & 61.20 & 58.46 & \textbf{60.58} & 27.65 & 32.92 & 0.00 & 22.45 \\
MiniMax-M3.1-Flash & max & 61.91 & 57.34 & 61.09 & \textbf{60.11} & 28.25 & 31.87 & 0.00 & 24.40 \\
step-5 & high & 58.22 & 54.18 & 57.16 & \textbf{56.52} & 26.24 & 30.28 & 0.00 & 23.87 \\
step-5 & max & 54.61 & 53.71 & 54.36 & \textbf{54.23} & 25.84 & 28.38 & 0.00 & 22.54 \\
step-5 & medium & 55.43 & 53.40 & 51.42 & \textbf{53.42} & 25.36 & 28.05 & 0.00 & 24.28 \\
deepseek-v4.1-flash-1017 & max & 42.72 & 55.40 & 59.32 & \textbf{52.48} & 25.38 & 27.10 & 0.00 & 24.30 \\
Qwen4-35B-A3B & high & 50.69 & 52.99 & 52.13 & \textbf{51.94} & 26.15 & 25.79 & 0.00 & 24.37 \\
deepseek-v4.1-flash-1017 & high & 49.63 & 47.93 & 49.04 & \textbf{48.87} & 23.72 & 25.14 & 0.00 & 22.02 \\
Qwen4-35B-A3B-FP8 & high & 48.63 & 48.86 & 49.06 & \textbf{48.85} & 24.55 & 24.30 & 0.00 & 23.46 \\
Qwen4-35B-A3B-FP8 & xhigh & 41.58 & 39.75 & 42.05 & \textbf{41.13} & 19.12 & 22.01 & 0.00 & 24.27 \\
Qwen4-35B-A3B & xhigh & 18.34 & 18.21 & 16.98 & \textbf{17.84} & 7.36 & 10.49 & 0.00 & 0.00 \\
\bottomrule
\end{tabular*}
\end{table}

Only three configurations earned family points: 15.83, 13.01 and 6.48 of 27.92 (Table~\ref{tab:comparison}). From the reported means we reconstruct 32 passes in 456 assignments: 26 of 342 blind and 6 of 114 mass-supplied cases (Supplementary Information, Sec.~S4). These are neither distinct systems nor independent trials. The groups differ, so their pass rates cannot isolate the effect of disclosing masses. Without family credit a grade cannot exceed 72.08.

\subsection{Differences across runs}
Three-draw means ranged from 17.84 to 87.45, with a median of 60.11. ChatGPT-6.3-astra and fable-5.2 scored 87.45 and 83.99. The former scored slightly lower on blind systems (41.42 versus 41.94), but higher on partial systems (46.03 versus 42.04). The difference of about 3.5 points is smaller than the ranges across their respective draws (11.27 and 17.13). Three unmatched draws cannot establish a stable ranking.

Qwen4-35B-A3B (xhigh) averaged 17.84 and recorded 0.0000 numerical force points. Its gap of 34.09 points from the high setting arose chiefly in numerical force (24.37 points) and mass (9.78). Different draws preclude attributing this gap to effort alone. The FP8 runs are distinct (Supplementary Information, Sec.~S4).

\section{Discussion}
\label{sec:discussion}
The pilot suggests a practical question for an investigator facing two good fits: \emph{What freedom allowed them to agree?} Digital Tycho illustrates a lesson about forming measurements, alongside three lessons from the fixed systems for testing scientific explanations.

(i) Scientific information can arise from an observation together with the context in which it was obtained \cite{handbook}. In the centered-target example, the image confirms the target and alignment, while the pointing context supplies the direction used as a measurement. For an off-axis target, the image also supplies an offset. The roles of context and observation therefore depend on the measurement: context can carry quantitative information rather than merely describe how an observation was taken.

(ii) A good fit does not establish that the underlying law is unique. An incorrect law may fit one system if adjustable parameters compensate for its error. Testing a shared law under different conditions can expose that error when the relevant constraints apply and the difference survives refitting. In J, a second moon tested whether one gravitational scale could explain both orbits.

(iii) A weak dynamical effect may accumulate into a measurable difference over a long baseline, but a longer or more precise record distinguishes explanations only if the difference remains after refitting. The height experiment illustrates this accumulation at fixed parameters, before refitting. A noninteger observing time can also separate periodic aliases.

(iv) More observations of the same kind cannot break an exact observational symmetry. Distinguishing equivalent descriptions requires independent information that breaks the symmetry. In A and C, even the shared-orbit constraint cannot fix the absolute force normalization; an independent calibration of that scale could break the ambiguity. A new station instead changes the parallax baseline and can constrain the observing geometry, but it does not by itself fix the force normalization.

More generally, when unknown quantities are entangled, one can seek observable combinations in which shared factors cancel or that are invariant under the relevant degeneracy, and seek independent constraints on quantities that remain indistinguishable. Isolating such combinations may require a dynamical model fitted to the observations.

This reasoning gives a way to plan a test without knowing the answer. For candidate law $i$ let $\mathcal D_i(c)$ contain the directions allowed at command $c$ by all fits still compatible with the earlier observations. The fits include unknown masses and initial states. For a target visible under both hypotheses, define
\begin{equation}
 \Delta(c)=\inf_{\substack{\boldsymbol u\in\mathcal D_1(c)\\
                         \boldsymbol v\in\mathcal D_2(c)}}
       \arccos(\boldsymbol u\cdot\boldsymbol v),
 \label{eq:separation}
\end{equation}
where the vectors are unit sightlines in a common frame. If the angular error is bounded by $\epsilon(c)$ and $\Delta(c)>2\epsilon(c)$, the triangle inequality implies that no measurement can agree with both sets. This sufficient condition concerns predictions, not the difference between two reported forecast errors. For several exposures the same parameter vector must account for the entire sequence under each law. Even when every sightline can be fitted separately, the sequence may rule out a model.

The challenge for an AI system is to construct these alternatives while choosing the observations. Tree-based symbolic regression couples a discrete search over expressions to continuous optimization of their parameters \cite{kommenda}. In a dynamical problem each alternative may require many integrations and new fits of the masses and starting states. The power of a proposed observation depends on the differences left after those fits (see Sec.~\ref{sec:newtonian-baseline}). Our height experiment isolates the signal before such refitting. The two moons test what happens after refitting (Sec.~\ref{sec:two-moons}): can the same scale account for both orbits? An open question is whether an agent can tell a weak but measurable difference from an exact observational ambiguity (e.g., Sec.~\ref{sec:scale-freedom}) before knowing the answer, and seek an independent constraint when more of the same data cannot decide. This would test how an investigator recognizes the limits of its evidence, not only how well it fits a candidate law.

Digital Tycho assesses the answers, not the optimality of observing policies. It assumes an ideal detector, known calibration and static distant stars. The family test probes a larger domain than the observed orbits and uses a particular normalization. It can reward a choice informed by prior knowledge and can reject an optically equivalent description. The observing record is therefore needed to interpret what a successful expression tells us about discovery.

\section{Conclusion}
Newton had to recognize that terrestrial weight and celestial motion could be consequences of the same interaction. Our benchmark starts from the premise that planetary motion is governed by a force law. It does not test whether an investigator can make that conceptual leap. It asks whether they can establish how a familiar law fails when they must first construct the measurements themselves. Constructing a measurement can require both the observation and its context, which can itself carry quantitative information.

On randomized systems, a useful numerical approximation was common, but only three of 19 configurations obtained any force-family credit. The fixed systems show that a good fit does not by itself identify a law. A change of target can test whether a shared law still fits under new constraints; a longer baseline can reveal a weak effect at fixed parameters; and an exact scale freedom requires independent information, not more exposures of the same kind. More generally, when unknowns are entangled, seeking observable combinations that cancel shared factors or remain invariant under a degeneracy can clarify what the data constrain. 

Digital Tycho makes these distinctions accessible to experiment by putting the telescope under the investigator's control. A next step is to let agents propose the objects and interactions themselves and specify an observation that would change their conclusion. This would test whether they can seek discriminating evidence and recognize when the available observations cannot settle an ambiguity.

\backmatter

\bmhead{Supplementary information}
The Supplementary Information includes the instrument checks, pilot observations and fitted parameters, scoring and results (Secs.~S1--S4), the long-baseline test of the height correction (Sec.~S5) and the proof of the normalization ambiguity (Sec.~S6).

\section*{Declarations}
\bmhead{Acknowledgements}
This work was supported by the National Natural Science Foundation of China (52394272). Additional support came from the National Key Research and Development Program of China (2023YFA0915300) and the Shanghai Science and Technology Innovation Action Plan (24JD1400700).

\bmhead{Data and code availability}
The \href{https://github.com/JianfengFD/Tycho}{Digital Tycho repository} provides the participant kit and the \href{https://github.com/JianfengFD/Tycho/tree/main/validation}{Solar System validation code}. Readers can operate the virtual telescope in the public pilot system G at \url{https://150.109.42.14/Tycho_GUI}. Reduced measurements, example exposures and verification code for the retired pilot are archived separately \cite{pilotdata}. The randomized evaluation archive (revision \texttt{950dfdf}) is restricted. Individual assignments, submissions and hidden systems are not distributed with the pilot data. Reproducing the pool-wide Newtonian control requires organizer access.

\bmhead{Author contributions}
Yusheng Chen and Ziyu Xu tested the benchmark and discussed the results. Yi-Xin Liu tested the benchmark and revised the manuscript. Jianfeng Li initiated the project, designed the study and reviewed the manuscript.

\bmhead{Competing interests}
The authors declare no conflicts of interest.

\bmhead{AI use disclosure}
ChatGPT and Codex assisted with observation planning, coding, analysis and writing. The authors take full responsibility for the content of this article.

\begingroup
\setlength{\bibsep}{.45em}
\interlinepenalty=10000
\clubpenalty=10000
\widowpenalty=10000
\let\startreferences\thebibliography
\renewcommand{\thebibliography}[1]{\startreferences{#1}\raggedright\setlength{\itemsep}{4pt}\interlinepenalty=10000}
\bibliography{references}
\endgroup

\end{document}